# FlashTransducer: Memory-Efficient RNN-T with IO Awareness

**Matthew Zhang**
Myrtle.ai
matthew@myrtle.ai

**Conor Williams**
Myrtle.ai
conor@myrtle.ai

## Abstract

Transducer models are ubiquitous in streaming and low-latency automatic speech recognition (ASR), but are notoriously memory-hungry. Their joint network materialises hidden activations and vocabulary logits at every cell of the $T \times U$ alignment lattice, requiring $\mathcal{O}(BTU(V + H))$ memory, which reaches tens of gigabytes at typical scales. Several operations on these logits, such as the LogSumExp and the logit gradient $\mathbf{dX}$, are also *memory-bandwidth-bound*. We introduce FlashTransducer, a family of exact, IO-aware fused kernels for the RNN-T joint network and logit normalisation, which exploit the fact that the loss's dynamic program consumes only three scalars per lattice cell. The *deep-fused* variant computes the joint network, LogSumExp and logit selection in a single kernel, reducing joint memory to $\mathcal{O}(BTU)$ at the cost of 33% more GEMM FLOPs from backward recomputation. The *shallow-fused* variant fuses only the memory-bound operations into the adjacent GEMMs, adding no FLOPs and negligible atomic traffic; its joint network and loss are up to 18% faster than NVIDIA Apex. Combined with memory-aware batch splitting, which decouples joint memory from batch size, shallow-fused matches full-batch Apex training throughput with 33–48% less memory.

## 1 Introduction and related work

The RNN Transducer (RNN-T) (Graves, 2012) is the dominant architecture for streaming and low-latency automatic speech recognition (ASR). It consists of an acoustic encoder, a label decoder and a joint network. During training, the joint network combines each of the $T$ encoder frames with each of the $U$ decoder states, forming a $T \times U$ *lattice* with a distribution over a vocabulary of size $V$ at every cell $(t, u)$. The probability of the target transcript is obtained by marginalising over all paths through the lattice. For a batch of $B$ utterances, the joint network therefore materialises $\mathcal{O}(BTUV)$ logits and $\mathcal{O}(BTUH)$ hidden activations, where $H$ is the joint hidden size. At typical ASR scales this reaches tens of gigabytes, dwarfing the memory of the encoder and decoder, limiting batch size and utterance length, and making it difficult to scale RNN-T to long-form audio or to the large vocabularies of multilingual models.

The logits are also slow to process. The LogSumExp that normalises them, the loss gradient with respect to them and the bias-gradient reduction over them are *memory-bandwidth-bound*: each makes a full pass over an $\mathcal{O}(BTUV)$ tensor in DRAM while performing only $\mathcal{O}(1)$ arithmetic per element (Figure 1a).

**Existing mitigations.** Batch splitting (Kuchaiev et al., 2019) runs the joint network and loss on fixed-size subsets of the batch. This bounds peak memory but underutilises the GPU when subsets are small. Pruned RNN-T (Kuang et al., 2022) evaluates the full joint only within a narrow band of the lattice; this is effective but changes the training objective. NVIDIA Apex (NVIDIA, 2026) fuses the broadcast addition with the ReLU and packs the lattice to remove padding, but the vocabulary projection, LogSumExp, loss gradient and bias-gradient reduction still run as separate kernels over materialised logits. None of these methods removes the DRAM round trips of the $\mathcal{O}(BTUV)$ logits while keeping the loss exact.

**IO-aware kernel fusion.** FlashAttention (Dao et al., 2022) showed that fusing a GEMM with the softmax that follows it avoids materialising the $N \times N$ attention matrix. Cut Cross-Entropy (Wijmans et al., 2025) and Liger Kernel (Hsu et al., 2024) apply the same idea to the LM head, avoiding the token-by-vocabulary logits. The RNN-T joint network has the same structure: a GEMM producing $\mathcal{O}(BTUV)$ logits, followed by a LogSumExp over $V$. Unlike the LM head, however, its loss couples all lattice cells through a dynamic program, so the logit gradient at each cell depends on forward and backward variables computed over the whole lattice. To our knowledge, IO-aware fusion has not previously been applied to transducers.

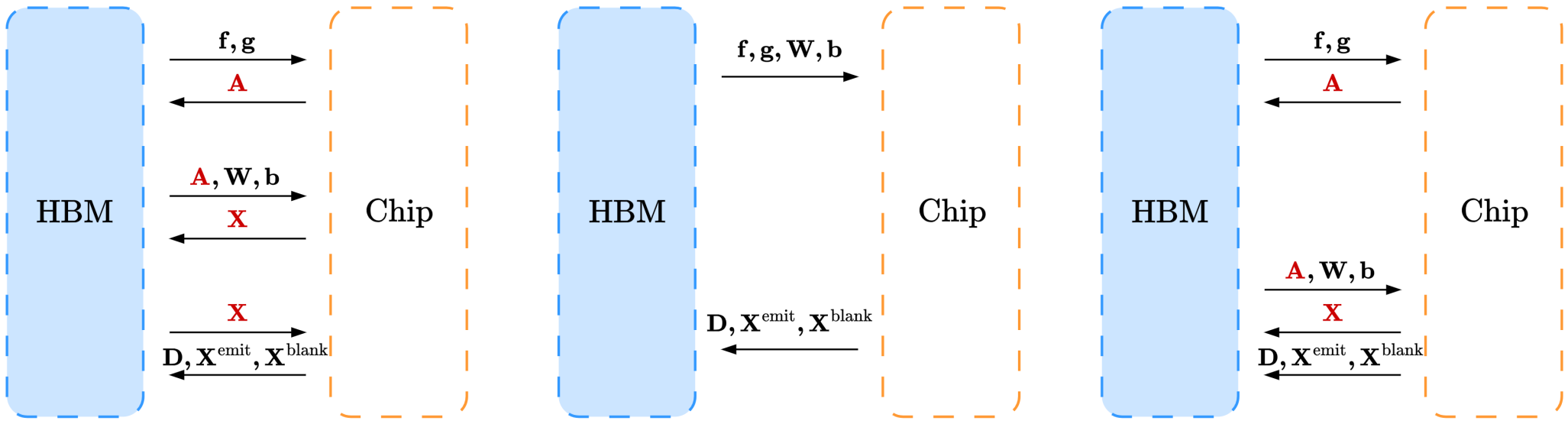

(a) Standard transducer

(b) Deep-fused

(c) Shallow-fused

Figure 1: **FlashTransducer eliminates memory-bandwidth-bound DRAM round trips.** Forward-pass DRAM I/O of each implementation; each group of arrows is one kernel. (a) The standard implementation runs three kernels and materialises $\mathbf{A}$ and $\mathbf{X}$; the LogSumExp kernel makes an extra full pass over $\mathbf{X}$. (b) Deep-fused reads only $\mathbf{f}, \mathbf{g}, \mathbf{W}, \mathbf{b}$ and writes the per-cell scalars $\mathbf{D}, \mathbf{X}^{\text{blank}}, \mathbf{X}^{\text{emit}}$; $\mathbf{A}$ and $\mathbf{X}$ never reach DRAM. (c) Shallow-fused still materialises $\mathbf{A}$ and $\mathbf{X}$, but fuses the LogSumExp and logit selection into the projection, so $\mathbf{X}$ is written once and never re-read. Red: the $\mathcal{O}(BTUH)$ and $\mathcal{O}(BTUV)$ tensors that dominate I/O.

**Contributions.** We introduce FlashTransducer, a family of exact, IO-aware fused kernels for the RNN-T joint network and logit normalisation.

1. **Deep-fused kernels** compute the joint activation, vocabulary projection, LogSumExp and logit selection in a single kernel, reducing joint memory from $\mathcal{O}(BTU(V + H))$ to $\mathcal{O}(BTU)$ at the cost of 33% more GEMM FLOPs from backward recomputation (Section 3.1).
2. **Shallow-fused kernels** fuse the LogSumExp into the forward projection, and the loss gradient and bias-gradient reduction into a backward GEMM. This removes the separate *memory-bandwidth-bound* passes with no extra GEMM FLOPs and negligible atomic traffic, making the joint network and loss up to 18% faster than NVIDIA Apex (Section 3.2, Section 4.4).
3. **Memory-aware batch splitting** packs utterances into groups bounded by total lattice size, decoupling joint memory from batch size while keeping the GPU saturated. With shallow-fused kernels, it matches full-batch Apex training throughput at 52–67% of its peak memory (Section 3.3, Section 4.5).
4. **An open-source TileLang implementation**, available at https://github.com/MyrtleSoftware/caiman-asr.

# 2 Preliminaries

## 2.1 Transducer

Given an acoustic feature sequence $\mathbf{x}$ of length $T$ and an output transcript $\mathbf{y}$ of length $U$, a transducer (Graves, 2012) computes the posterior $P(\mathbf{y} \mid \mathbf{x})$ by marginalising over all alignments $\mathbf{a}$ between $\mathbf{x}$ and $\mathbf{y}$:

$$P(\mathbf{y} \mid \mathbf{x}) = \sum_{\mathbf{a} \in \mathcal{B}^{-1}(\mathbf{y})} P(\mathbf{a} \mid \mathbf{x}), \tag{1}$$

where $\mathcal{B}$ collapses an alignment to its transcript by removing blanks.

$P(\mathbf{a} \mid \mathbf{x})$ is parameterised by an encoder, a decoder and a joint network. The encoder maps $\mathbf{x}$ to features $\mathbf{f} = [f_0, ..., f_{T-1}] \in \mathbb{R}^{T \times H}$, and the decoder maps $\mathbf{y}$ to predictions $\mathbf{g} = [g_0, ..., g_{U-1}] \in \mathbb{R}^{U \times H}$. The joint network combines the two with an outer operation (e.g. addition), followed by a non-linearity and a linear projection to vocabulary logits at every lattice cell:

$$\mathbf{f} = \text{Encoder}(\mathbf{x}) \tag{2}$$

$$\mathbf{g} = \text{Decoder}(\mathbf{y}) \tag{3}$$

$$\mathbf{X}_{t,u} = \text{Joint}(f_t, g_u) \tag{4}$$

$$P(v \mid t, u) = \text{Softmax}\big(\mathbf{X}_{t,u}\big)_v, \quad v \in \mathcal{V}. \tag{5}$$

The training loss depends on the vocabulary distribution only through the emit and blank probabilities $p_{t,u}^{\text{emit}} = P(v = y_{u+1} \mid t, u)$ and $p_{t,u}^{\text{blank}} = P(v = \phi \mid t, u)$, collected into $\mathbf{P}^{\text{emit}}, \mathbf{P}^{\text{blank}} \in \mathbb{R}^{T \times U}$. The forward–backward algorithm maps these to the log-domain forward and backward variables $\boldsymbol{\alpha}, \boldsymbol{\beta} \in \mathbb{R}^{T \times U}$ and the loss $\mathcal{L}_{\text{RNN-T}} = -\log P(\mathbf{y} \mid \mathbf{x})$:

$$\boldsymbol{\alpha}, \boldsymbol{\beta} = \text{DP}\big(\mathbf{P}^{\text{emit}}, \mathbf{P}^{\text{blank}}\big), \quad \mathcal{L}_{\text{RNN-T}} = -\beta_{0,0}. \tag{6}$$

At inference time the transcript is unknown, so the decoder is driven autoregressively by its own emissions. Starting from $t = u = 0$, each step evaluates the joint network and softmax (Eqs. (4)–(5)) and selects a token: a blank $\phi$ advances $t$, whereas a label advances $u$ and extends the hypothesis.

We build fused kernels for the forward and backward autograd functions of Eqs. (4)–(5) that are mathematically equivalent to the standard implementation, which we review next.

## 2.2 Standard transducer implementation

Given encoder features $\mathbf{f} \in \mathbb{R}^{T \times H}$, decoder features $\mathbf{g} \in \mathbb{R}^{U \times H}$, joint projection weights $\mathbf{W} \in \mathbb{R}^{H \times V}$ and bias $\mathbf{b} \in \mathbb{R}^V$, target labels $\mathbf{y} = (y_1, ..., y_U) \in \mathcal{V}^U$ and blank index $\phi$, we want the transition log-probabilities $\log \mathbf{P}^{\text{emit}}, \log \mathbf{P}^{\text{blank}} \in \mathbb{R}^{T \times U}$:

$$\mathbf{A} = \text{ReLU}(\mathbf{f} \oplus \mathbf{g}) \in \mathbb{R}^{T \times U \times H}, \tag{7a}$$

$$\mathbf{X} = \mathbf{A}\mathbf{W} + \mathbf{b} \in \mathbb{R}^{T \times U \times V}, \tag{7b}$$

$$\mathbf{D} = \text{LogSumExp}(\mathbf{X}) \in \mathbb{R}^{T \times U}, \tag{7c}$$

$$\log \mathbf{P}^{\text{emit}} = \mathbf{X}^{\text{emit}} - \mathbf{D} \in \mathbb{R}^{T \times U}, \quad \log \mathbf{P}^{\text{blank}} = \mathbf{X}^{\text{blank}} - \mathbf{D} \in \mathbb{R}^{T \times U}, \tag{7d}$$

where $\oplus$ is broadcast addition, $(\mathbf{f} \oplus \mathbf{g})_{t,u} = f_t + g_u$; the LogSumExp is over the vocabulary dimension; and $\mathbf{X}_{t,u}^{\text{emit}} = \mathbf{X}_{t,u,y_{u+1}}$, $\mathbf{X}_{t,u}^{\text{blank}} = \mathbf{X}_{t,u,\phi}$; batch dimension omitted for simplicity.

Given $\boldsymbol{\alpha}, \boldsymbol{\beta}$ from the dynamic program, the backward pass computes:

$$\mathbf{dX} = \text{dLdX}(\mathbf{X}, \mathbf{D}, \boldsymbol{\alpha}, \boldsymbol{\beta}, \mathcal{L}_{\text{RNN-T}}) \in \mathbb{R}^{T \times U \times V}, \tag{8a}$$

$$\mathbf{dW} = \sum_{t,u} \mathbf{A}_{t,u}^\top \mathbf{dX}_{t,u} \in \mathbb{R}^{H \times V}, \quad \mathbf{db} = \sum_{t,u} \mathbf{dX}_{t,u} \in \mathbb{R}^V, \tag{8b}$$

$$\mathbf{dA} = \big(\mathbf{dX}\ \mathbf{W}^\top\big) \odot \mathbb{1}[\mathbf{A} > 0] \in \mathbb{R}^{T \times U \times H}, \tag{8c}$$

$$\mathbf{df} = \sum_{u} \mathbf{dA} \in \mathbb{R}^{T \times H}, \quad \mathbf{dg} = \sum_{t} \mathbf{dA} \in \mathbb{R}^{U \times H}, \tag{8d}$$

where dLdX returns the gradient of the RNN-T loss with respect to the logits and $\odot$ is the elementwise product.

Materialising $\mathbf{A}$, $\mathbf{X}$ and their gradients in DRAM gives the standard implementation an $\mathcal{O}(BTU(V + H))$ memory footprint. Moreover, LogSumExp, dLdX and the $\mathbf{db}$ reduction each make one or two passes over an $\mathcal{O}(BTUV)$ tensor with only $\mathcal{O}(1)$ arithmetic per element, making them memory-bandwidth-bound (Section 2.3). Section 3 fuses these operations into the adjacent GEMMs; the deep-fused variant additionally recomputes activations in the backward pass, trading GEMM FLOPs for memory.

## 2.3 GPU kernel fusion

**Memory hierarchy.** A GPU has two main levels of memory. Off-chip DRAM is large (tens of GB) but relatively slow. On-chip SRAM, comprising shared memory and registers, is small (hundreds of KB per streaming multiprocessor, SM) but roughly an order of magnitude faster (Dao et al., 2022). A kernel is launched as a grid of thread blocks, each scheduled on an SM, which loads input tiles from DRAM into SRAM, computes on them, and writes results back to DRAM.

**Arithmetic intensity.** A kernel's runtime is bounded by either compute or DRAM bandwidth, depending on its arithmetic intensity (FLOPs per byte of DRAM traffic). A kernel is *memory-bandwidth-bound* when its intensity falls below the GPU's ridge point, the ratio of peak throughput to bandwidth: roughly 160 FLOP/byte on an RTX 4090. LogSumExp, dLdX and $\mathbf{db}$ have an intensity of order 1 FLOP/byte, two orders of magnitude below the ridge point, whereas the joint GEMMs are compute-bound at typical $H$ and $V$. The memory-bound passes therefore run at a small fraction of peak throughput despite doing negligible arithmetic.

**Kernel fusion.** In a standard framework implementation, each operation is a separate kernel that writes its full output to DRAM for the next to read. Kernel fusion merges a chain of operations into one kernel, so intermediates stay in SRAM, removing both their I/O and their memory footprint. A memory-bound operation fused into an adjacent compute-bound GEMM is effectively free: it acts on the GEMM's output tile while that tile is still in SRAM. Fusing a GEMM with a reduction over its output dimension, such as a LogSumExp over $V$, requires tiling that dimension and computing the reduction incrementally.

**Online LogSumExp.** With the vocabulary split into tiles $\mathcal{V}_1, ..., \mathcal{V}_K$ and $D = -\infty$ initially, the LogSumExp is accumulated tile by tile (Milakov and Gimelshein, 2018):

$$m = \max\left(D, \max_{v \in \mathcal{V}_k} X_v\right), \quad D \leftarrow m + \log\left(e^{D-m} + \sum_{v \in \mathcal{V}_k} e^{X_v - m}\right). \tag{9}$$

After the last tile, $\mathbf{D} = \text{LogSumExp}(\mathbf{X})$ exactly, and subtracting the running maximum $m$ keeps every exponent non-positive for numerical stability. We denote this update $\text{onlineLSE}(D, \mathbf{X}_{\text{tile}})$.

**Recomputation.** An intermediate needed in the backward pass can be stored during the forward pass, costing memory, or recomputed from its inputs, costing FLOPs. For large intermediates that are cheap to recompute, recomputation reduces peak memory at a modest runtime cost. FlashAttention (Dao et al., 2022) recomputes the attention matrix in this way; FlashTransducer's deep-fused variant does the same for $\mathbf{A}$ and $\mathbf{X}$ (Section 3.1).

# 3 FlashTransducer implementations

We propose two fused implementations of the joint network and logit normalisation, which differ in how much of (7) they fuse (Figure 2).

**Deep-fused** FlashTransducer fuses Eqs. 7a to 7d into a single kernel that reads $\mathbf{f}, \mathbf{g}, \mathbf{W}, \mathbf{b}$ and returns the per-cell quantities $\mathbf{D}, \mathbf{X}^{\text{blank}}, \mathbf{X}^{\text{emit}}$. None of $\mathbf{A}, \mathbf{X}, \mathbf{dA}, \mathbf{dX}$ is materialised in DRAM, reducing memory by orders of magnitude at the cost of recomputation in the backward pass.

**Shallow-fused** FlashTransducer fuses only Eqs. 7b to 7d and the corresponding logit- and bias-gradient computations. It still materialises $\mathbf{A}, \mathbf{X}$ and their gradients, but fuses the memory-bound LogSumExp, dLdX and $\mathbf{db}$ into the adjacent GEMMs, removing their separate DRAM passes.

Orthogonally, **memory-aware batch splitting** bounds the memory of the joint network relative to the encoder and decoder. This section describes the forward passes; the backward passes are in Section A.1 and Section A.2.

**Implementation.** All kernels are written in TileLang (Wang et al., 2025), a Python-embedded language for tile-level GPU programming in which kernels are expressed as dataflow over tiles and the compiler handles thread binding, memory layout and software pipelining. The kernels compile to CUDA, are exposed as PyTorch autograd functions, and have their tile sizes $(b_T, b_U, b_V, b_H)$ autotuned per GPU.

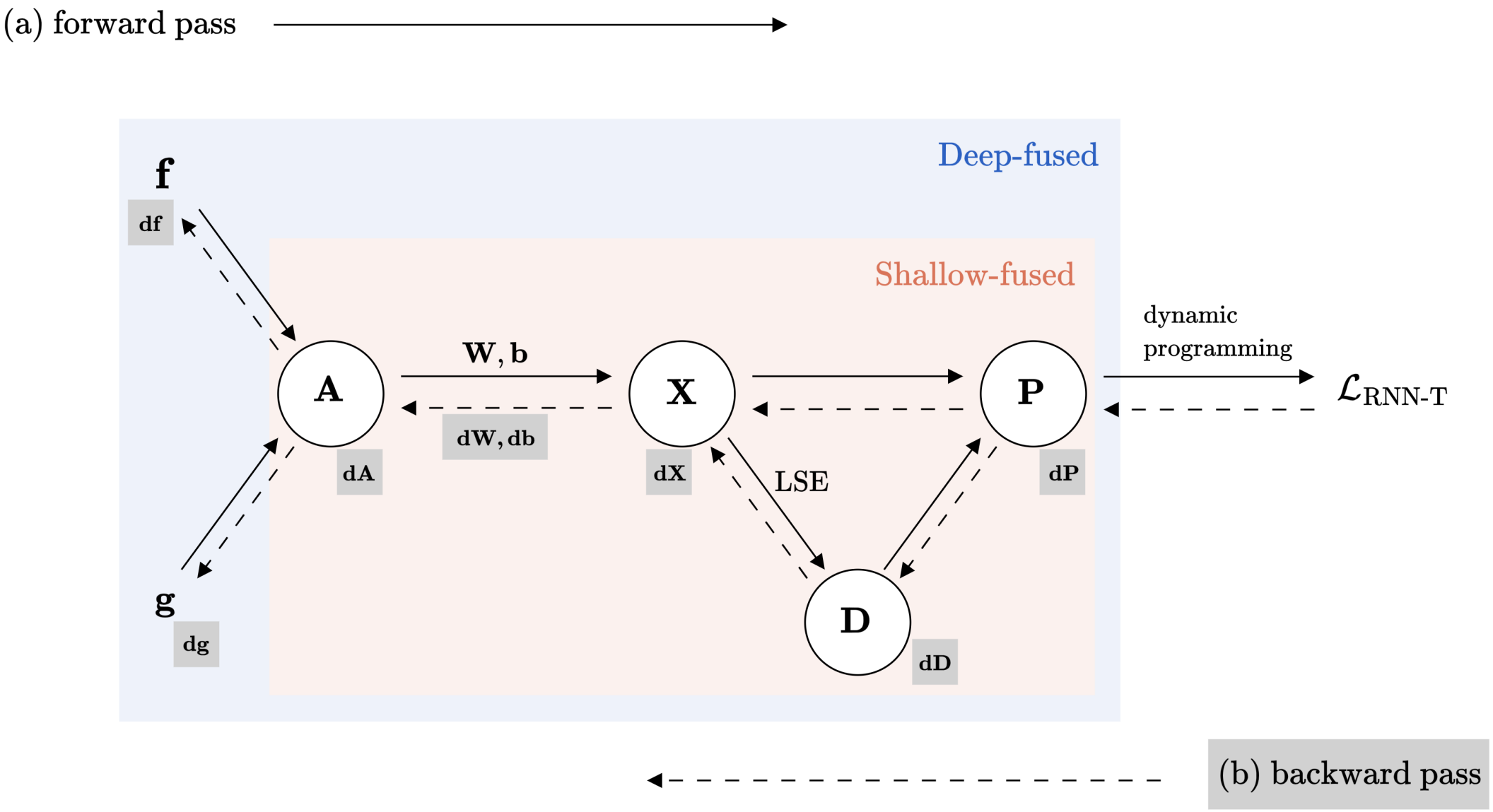

Figure 2: **Operations fused by each FlashTransducer variant.** Computational graph of the joint network and loss; solid arrows: forward pass, dashed arrows: backward pass. Shallow-fused (orange) fuses the projection, LogSumExp, logit gradient and bias gradient; deep-fused (blue) also fuses the joint activation.

## 3.1 Deep-fused FlashTransducer

Deep-fused FlashTransducer computes Eqs. 7a to 7d in a single kernel, writing back only the three per-cell scalars $\mathbf{D}, \mathbf{X}^{\text{blank}}, \mathbf{X}^{\text{emit}} \in \mathbb{R}^{B \times T \times U}$, from which the transition log-probabilities follow by Eq. 7d. Following FlashAttention (Dao et al., 2022), it combines tiling, an online LogSumExp and backward recomputation.

**Forward pass** (Algorithm 1). Each thread block owns a $b_T \times b_U$ tile of lattice cells from one utterance and iterates over the vocabulary in tiles of size $b_V$. For each vocabulary tile, it streams over $H$, loading tiles of $\mathbf{f}, \mathbf{g}, \mathbf{W}$, forming $\mathbf{A}_{\text{tile}} = \text{ReLU}(\mathbf{f} \oplus \mathbf{g})$ in SRAM and accumulating $\mathbf{X}_{\text{tile}} = \mathbf{A}_{\text{tile}} \mathbf{W} + \mathbf{b}$. The completed $\mathbf{X}_{\text{tile}}$ is folded into the running LogSumExp $\mathbf{D}_{\text{tile}}$, its blank and emit logits are extracted, and it is discarded.

**Algorithm 1:** Deep-fused FLASHTRANSDUCER Forward Pass

**Input** (DRAM): $\mathbf{f} \in \mathbb{R}^{B \times T \times H}$, $\mathbf{g} \in \mathbb{R}^{B \times U \times H}$, $\mathbf{W} \in \mathbb{R}^{H \times V}$, $\mathbf{b} \in \mathbb{R}^{V}$.<br>
**Output** (DRAM): $\mathbf{D}, \mathbf{X}^{\text{blank}}, \mathbf{X}^{\text{emit}} \in \mathbb{R}^{B \times T \times U}$.<br>
**Tiles** (SRAM): $\mathbf{A}_{\text{tile}} \in \mathbb{R}^{b_T \times b_U \times b_H}$, $\mathbf{X}_{\text{tile}} \in \mathbb{R}^{b_T \times b_U \times b_V}$; $\mathbf{X}_{\text{tile}}^{\text{blank}}$, $\mathbf{X}_{\text{tile}}^{\text{emit}}$, $\mathbf{D}_{\text{tile}} \in \mathbb{R}^{b_T \times b_U}$.

- **launch grid** over blocks $(b, i, j)$, $b = 1..B, i = 1..\lceil T/b_T \rceil, j = 1..\lceil U/b_U \rceil$
  - init $\mathbf{D}_{\text{tile}} \leftarrow -\infty$ ▷ initialise onlineLSE state
  - **for** $v = 1..\lceil V/b_V \rceil$
    - $\mathbf{X}_{\text{tile}} \leftarrow \text{broadcast}\big(\mathbf{b}_{[v]}\big)$
    - **for** $h = 1..\lceil H/b_H \rceil$
      - load $\mathbf{f}_{[b,i,h]}, \mathbf{g}_{[b,j,h]}, \mathbf{W}_{[h,v]}$
      - $\mathbf{A}_{\text{tile}} \leftarrow \text{ReLU}\big(\mathbf{f}_{[b,i,h]} \oplus \mathbf{g}_{[b,j,h]}\big)$
      - $\mathbf{X}_{\text{tile}} \leftarrow \mathbf{X}_{\text{tile}} + \mathbf{A}_{\text{tile}} \mathbf{W}_{[h,v]}$
    - **end for**
    - $\mathbf{D}_{\text{tile}} \leftarrow \text{onlineLSE}(\mathbf{D}_{\text{tile}}, \mathbf{X}_{\text{tile}})$ ▷ running LogSumExp over $V$
    - $\big(\mathbf{X}_{\text{tile}}^{\text{blank}}, \mathbf{X}_{\text{tile}}^{\text{emit}}\big) \leftarrow \text{select}_{\phi,\, y_{u+1}}(\mathbf{X}_{\text{tile}})$ ▷ capture blank / emit logits
  - **end for**
  - store $\mathbf{X}_{\text{tile}}^{\text{blank}}, \mathbf{X}_{\text{tile}}^{\text{emit}}, \mathbf{D}_{\text{tile}}$ at $[b, i, j]$
- **end**

**Backward pass.** The backward pass recomputes $\mathbf{A}$ and $\mathbf{X}$ tile by tile from the inputs. Unlike the forward pass, it also parallelises over $V$, and accumulates $\mathbf{dW}, \mathbf{db}, \mathbf{df}, \mathbf{dg}$ with atomic adds (Section A.1). Neither pass writes an $\mathcal{O}(BTUV)$ or $\mathcal{O}(BTUH)$ tensor, so joint memory falls from $\mathcal{O}(BTU(V + H))$ to $\mathcal{O}(BTU)$.

**Cost.** The memory savings have two costs. First, the standard implementation runs one GEMM in the forward pass and two in the backward pass; recomputing $\mathbf{X}$ adds a fourth, i.e. 33% more GEMM FLOPs. Second, atomic accumulation limits the backward kernel to 48% of peak tensor-core throughput in our current implementation (Section 4.3). Since the joint network and loss take 60% of training time in our setup (Section 4.1), these costs matter end to end. This motivates the shallow-fused variant, which avoids recomputation and nearly all atomics at the cost of materialising $\mathbf{X}$.

## 3.2 SHALLOW-FUSED FLASHTRANSDUCER

Shallow-fused FLASHTRANSDUCER fuses only Eqs. 7b to 7d and the corresponding gradient computations. $\mathbf{A}$ is computed by PyTorch and materialised in DRAM. Each memory-bound operation is fused into its neighbouring GEMM: the LogSumExp into the forward projection, and dLdX and the $\mathbf{db}$ reduction into the backward $\mathbf{dA}$ GEMM. The GEMM count matches the standard implementation, so nothing is recomputed. Every thread block owns its $\mathbf{dA}$ and $\mathbf{dX}$ tiles; only the $V$-length $\mathbf{db}$ reduction uses atomics, adding negligible traffic.

**Forward pass** (Algorithm 2). The forward pass mirrors Algorithm 1, except that $\mathbf{A}$ is loaded from DRAM rather than recomputed, and each completed $\mathbf{X}_{\text{tile}}$ is written to DRAM after being folded into the running LogSumExp and having its blank and emit logits extracted.

**Algorithm 2:** Shallow-fused FLASHTRANSDUCER Forward Pass

**Input** (DRAM): $\mathbf{A} \in \mathbb{R}^{B \times T \times U \times H}$, $\mathbf{W} \in \mathbb{R}^{H \times V}$, $\mathbf{b} \in \mathbb{R}^{V}$.<br>
**Output** (DRAM): $\mathbf{X} \in \mathbb{R}^{B \times T \times U \times V}$, $\mathbf{D}, \mathbf{X}^{\text{blank}}, \mathbf{X}^{\text{emit}} \in \mathbb{R}^{B \times T \times U}$.<br>
**Tiles** (SRAM): $\mathbf{A}_{\text{tile}} \in \mathbb{R}^{b_T \times b_U \times b_H}$, $\mathbf{X}_{\text{tile}} \in \mathbb{R}^{b_T \times b_U \times b_V}$; $\mathbf{X}_{\text{tile}}^{\text{blank}}$, $\mathbf{X}_{\text{tile}}^{\text{emit}}$, $\mathbf{D}_{\text{tile}} \in \mathbb{R}^{b_T \times b_U}$.

- **launch grid** over blocks $(b, i, j)$, $b = 1..B, i = 1..\lceil T/b_T \rceil, j = 1..\lceil U/b_U \rceil$
  - init $\mathbf{D}_{\text{tile}} \leftarrow -\infty$ ▷ initialise onlineLSE state
  - **for** $v = 1..\lceil V/b_V \rceil$
    - $\mathbf{X}_{\text{tile}} \leftarrow \text{broadcast}\left(\mathbf{b}_{[v]}\right)$
    - **for** $h = 1..\lceil H/b_H \rceil$
      - load $\mathbf{A}_{[b,i,j,h]}, \mathbf{W}_{[h,v]}$
      - $\mathbf{X}_{\text{tile}} \leftarrow \mathbf{X}_{\text{tile}} + \mathbf{A}_{[b,i,j,h]} \mathbf{W}_{[h,v]}$
    - **end for**
    - $\mathbf{D}_{\text{tile}} \leftarrow \text{onlineLSE}(\mathbf{D}_{\text{tile}}, \mathbf{X}_{\text{tile}})$ ▷ running LogSumExp over $V$
    - $\left(\mathbf{X}_{\text{tile}}^{\text{blank}}, \mathbf{X}_{\text{tile}}^{\text{emit}}\right) \leftarrow \text{select}_{\phi,\, y_{u+1}}(\mathbf{X}_{\text{tile}})$ ▷ capture blank / emit logits
    - store $\mathbf{X}_{\text{tile}} \rightarrow \mathbf{X}_{[b,i,j,v]}$
  - **end for**
  - store $\mathbf{X}_{\text{tile}}^{\text{blank}}, \mathbf{X}_{\text{tile}}^{\text{emit}}, \mathbf{D}_{\text{tile}}$ at $[b, i, j]$
- **end**

**Backward pass.** A single kernel computes $\mathbf{dX}$ from $\mathbf{X}$ on the fly, feeds it into the GEMM $\mathbf{dA} = \mathbf{dX}\ \mathbf{W}^\top$, and reduces it into $\mathbf{db}$; PyTorch computes $\mathbf{dW}, \mathbf{df}, \mathbf{dg}$ (Section A.2). Since $\mathbf{X}$ is no longer needed once $\mathbf{dX}$ is formed, $\mathbf{dX}$ overwrites $\mathbf{X}$ in place (Li et al., 2019). This aliasing applies equally to the standard implementation, and we use it for all methods in Section 4.

**Cost.** Shallow fusion reduces DRAM traffic but not the asymptotic footprint, which remains $\mathcal{O}(BTU(V + H))$. We bound peak memory with memory-aware batch splitting.

### 3.3 MEMORY-AWARE BATCH SPLITTING

The joint network and loss hold $\mathcal{O}(BTU(V + H))$ activations, against $\mathcal{O}(B(T + U)H)$ for the encoder and decoder, so they dominate peak memory. Batch splitting (Kuchaiev et al., 2019) keeps the encoder batched but runs the joint network and loss on subsets of a fixed number of utterances, freeing each subset's logits before processing the next.

Splitting by utterance count has two drawbacks: joint memory scales with the total lattice size $\sum_b T_b U_b$, which varies widely between subsets of equal count, and a subset of short utterances has too few lattice cells to saturate the GPU. We instead split by memory, packing utterances greedily into groups whose total lattice size $\sum_{b \in \mathcal{G}} T_b U_b$ stays below a threshold $\tau$ (Algorithm 3). $\tau$ is tuned so that each group is large enough to saturate the GPU yet small enough to fit in memory; per-sample and full-batch training are its small and large limits. The scheme is independent of the joint implementation; we pair it with shallow-fused FLASHTRANSDUCER to bound its footprint.

**Algorithm 3:** Memory-aware Batch Splitting

**Input**: batch $(\mathbf{x}, \mathbf{y})$ with lengths $T_b, U_b$; threshold $\tau$.

$\mathbf{f} \leftarrow \text{Encoder}(\mathbf{x}), \mathbf{g} \leftarrow \text{Decoder}(\mathbf{y})$ ▷ batched<br>
greedily partition $\{1..B\}$ into groups $\mathcal{G}_1, ..., \mathcal{G}_K$ with $\sum_{b \in \mathcal{G}_k} T_b U_b < \tau$<br>
**for** $k = 1..K$<br>
    $\text{JointLoss}\left(\mathbf{f}_{[\mathcal{G}_k]}, \mathbf{g}_{[\mathcal{G}_k]}\right)$ ▷ fwd + bwd; accumulate $\mathbf{dW}, \mathbf{db}$<br>
    release group intermediates<br>
**end for**<br>
backpropagate $\mathbf{df}, \mathbf{dg}$ through Encoder, Decoder ▷ batched

# 4 Experimental results

We compare FlashTransducer with two widely used RNN-T implementations, TorchAudio (Yang et al., 2022) and NVIDIA Apex (NVIDIA, 2026), all of which compute the same exact loss. We profile a training step to locate the cost of the joint network and loss (Section 4.1), measure DRAM traffic and peak memory (Section 4.2), benchmark the joint network and loss in isolation (Section 4.3), vary model size (Section 4.4), and evaluate end-to-end training with memory-aware batch splitting (Section 4.5).

**Setup.** All experiments run on an NVIDIA RTX 4090 (24 GB) with FP16 inputs and FP32 accumulation. Unless stated otherwise, we use $B = 8$, the *medium* joint network ($H = 768$, $V = 8704$; Section 4.4) and $U = 0.21T$, the median ratio in LibriSpeech train-960 (Panayotov et al., 2015). The *median shape* is the median LibriSpeech utterance, $T = 230$, $U = 48$. Timings are medians over 20 runs.

## 4.1 Profiling the standard transducer

We first profile a training step with Apex, the fastest widely used implementation (Figure 3). The joint network and loss take 60% of the step (104 of 174 ms), nearly twice the encoder. Within them, the GEMMs perform 99.9% of the FLOPs but take only 73% of the time. Most of the remainder goes to three memory-bound passes over the logits: LogSumExp (6%), dLdX (12%) and $\mathbf{db}$ (6%), which together take 24% of the time for 0.07% of the FLOPs.

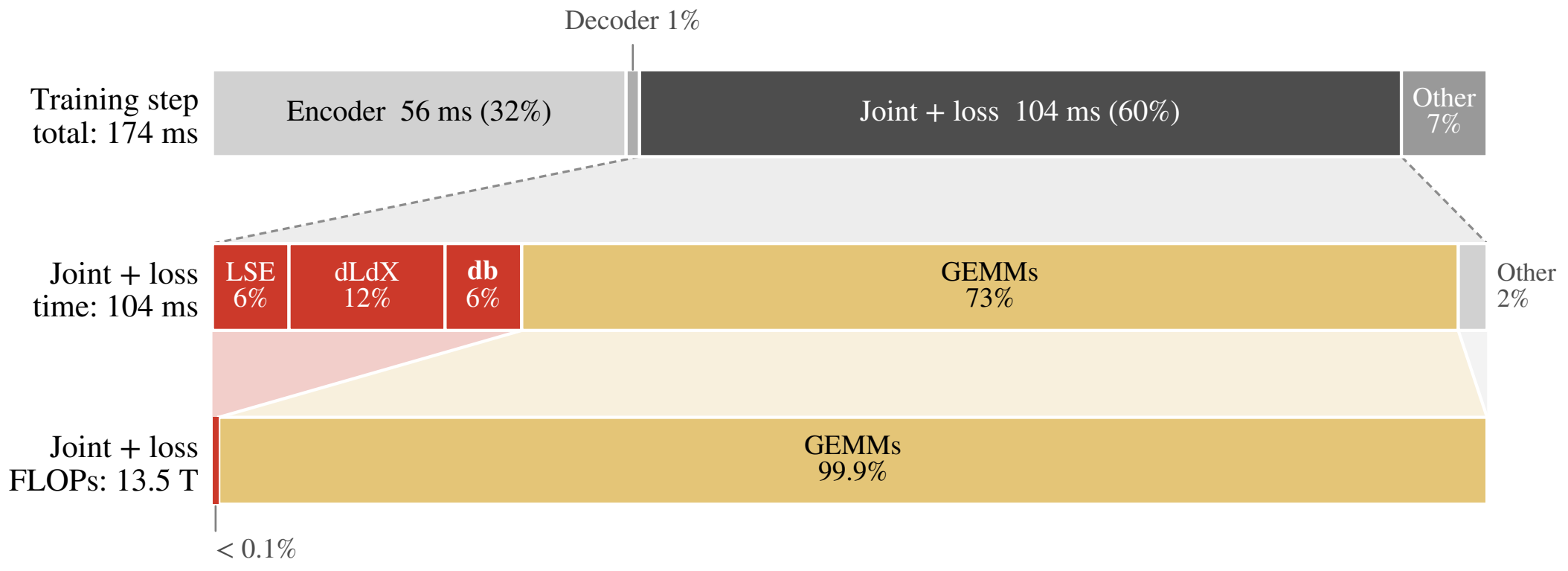

Figure 3: **The joint network and loss take 60% of an Apex training step; three memory-bound passes take 24% of that time for 0.07% of the FLOPs.** Top: training-step time by stage. Bottom: joint + loss time and FLOPs by kernel; bands link each kernel's two shares. Red: passes over the $\mathcal{O}(BTUV)$ logits (the red FLOP segment is widened for visibility). LogSumExp and $\mathbf{db}$ only read the logits, while dLdX reads $\mathbf{X}$ and writes $\mathbf{dX}$, taking twice as long.

## 4.2 Memory traffic and footprint

Figure 4 reports the DRAM traffic and peak memory of the joint network and loss. In the forward pass, shallow-fused writes $\mathbf{X}$ once and never re-reads it, cutting traffic from 13 to 7.5 GB. Its backward traffic exceeds Apex's (40 vs 35 GB) because the fused kernel re-reads $\mathbf{X}$ once per $H$ tile (Section A.2), but these reads occur inside a compute-bound GEMM and are largely hidden (Section 4.3). Since both store $\mathbf{A}$ and $\mathbf{X}$, total traffic and peak memory are similar to Apex. Deep-fused reads only the inputs and writes the per-cell scalars, reducing total traffic to 0.5 GB and peak memory to 0.1–0.2 GB, over $30\times$ less than Apex.

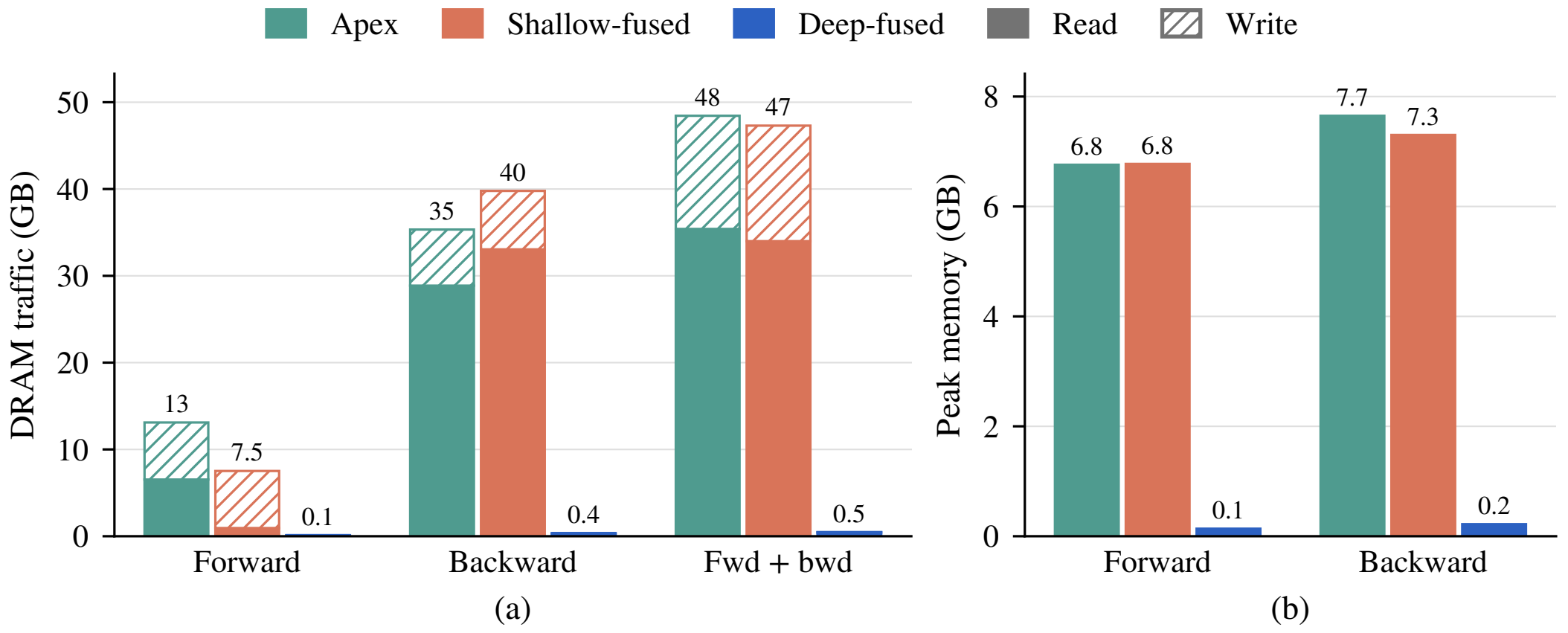

Figure 4: **Shallow fusion removes the forward re-read of the logits; deep fusion removes almost all traffic and memory.** (a) DRAM traffic of the joint network and loss per pass, measured with Nsight Compute; solid: read, hatched: write. (b) Peak allocated memory per pass; Input is batch of 32 LibriSpeech-length utterances (337k lattice cells, $2.9 \times 10^9$ logits).

## 4.3 Kernel benchmarks

We benchmark the joint network and loss in isolation with the medium model, sweeping $T$ from 32 to 2048 with $U = 0.21T$ to cover the utterance lengths seen in training. Results are plotted against the number of logits $BTUV$, which determines the peak memory of the standard implementation (Figure 5).

**Runtime.** Shallow-fused overtakes Apex above about $10^8$ logits (Figure 5c): it is 4% faster at the median shape, and 10–11% faster from $T = 512$, as the fused passes become a larger share of the work. Below $10^8$ logits it is slower, because its forward grid parallelises only over lattice tiles, so small lattices launch too few thread blocks to fill the GPU. Deep-fused is 1.7–2.3$\times$ slower than Apex, owing to its recomputation GEMM and atomic accumulation. TorchAudio, which operates on the padded lattice, is $2.3\times$ slower than Apex at the median shape.

**Memory.** Deep-fused runs every configuration up to $T = 2048$ ($6.1 \times 10^{10}$ logits) within 0.47 GiB, a footprint $30\times$ smaller than Apex's at the median shape and $108\times$ smaller at $T = 768$, the largest shape Apex fits (Figure 5d). Shallow-fused and Apex both store $\mathbf{A}$ and $\mathbf{X}$, so their footprints are similar and both run out of memory at $T = 896$ ($1.2 \times 10^{10}$ logits). TorchAudio also stores the logit gradient and fails beyond $2^{31}$ logits.

**Tensor-core utilisation.** Shallow-fused reaches 80% of peak tensor-core throughput in both passes, against 78% and 77% for Apex (Table 1). Apex's projection GEMM alone is equally efficient; the gap comes from its separate memory-bound kernels. The deep-fused forward reaches 76% of peak despite forming $\mathbf{A}$ on the fly, but its backward reaches only 48%. Replacing all atomic adds with plain stores raises this to 57% (93.7 TFLOP/s), so atomics account for about 16% of the backward time (Section A.4).

**Implications for training.** Every implementation needs a large enough lattice to use the GPU efficiently, and every implementation except deep-fused needs memory linear in the number of logits. The joint network should therefore process groups large enough to saturate the GPU but small enough to fit in memory, which is exactly what memory-aware batch splitting does (Section 4.5).

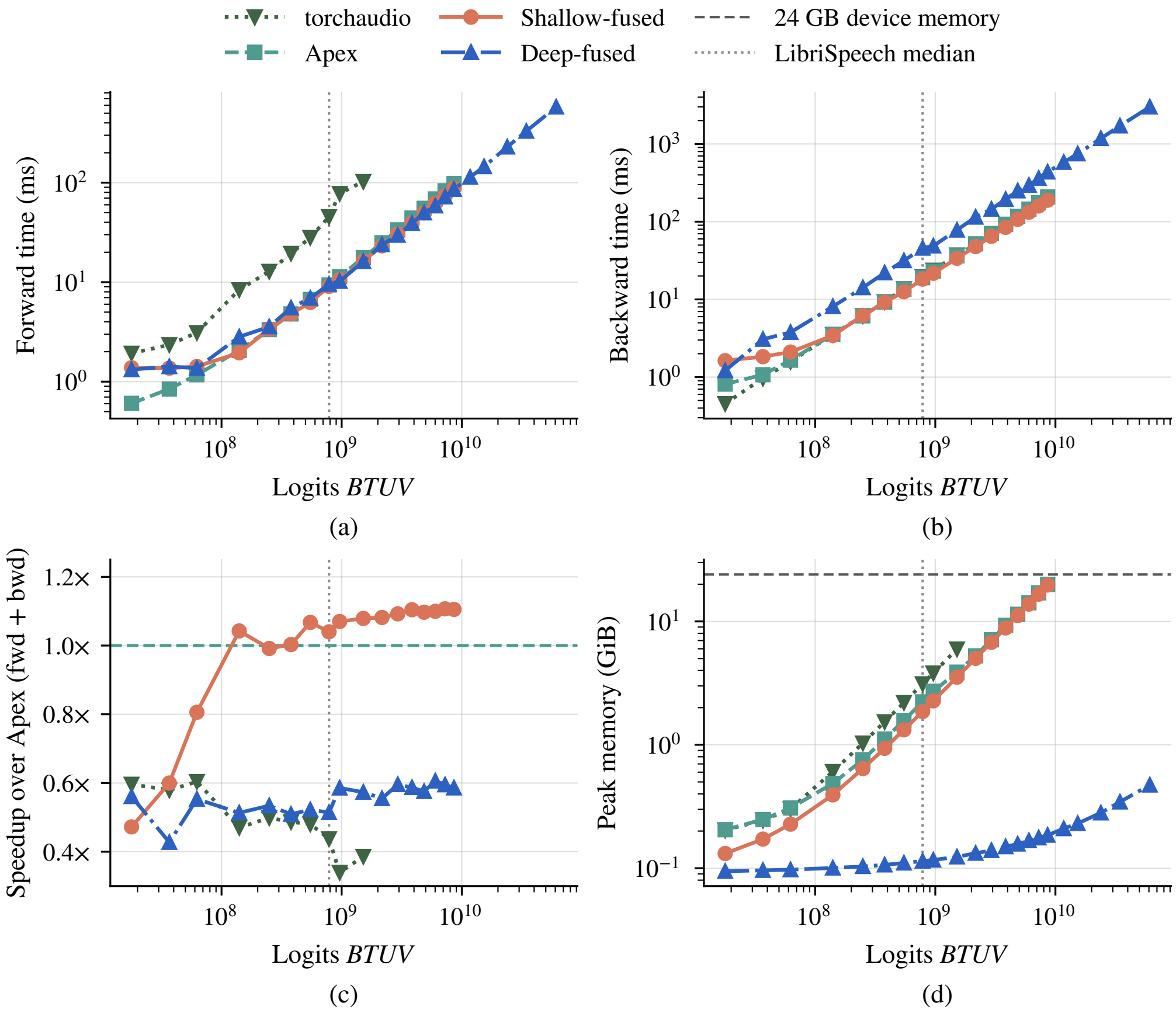

Figure 5: **Shallow-fused overtakes Apex above $10^8$ logits; deep-fused uses up to 108× less memory.** (a) Forward and (b) backward time, (c) speedup over Apex and (d) peak memory of the joint network and loss. Dotted line: median shape. TorchAudio computes the logit gradient in its forward pass, so its (a)/(b) split is not comparable.

Table 1: **Tensor-core utilisation** at the median shape, as GEMM throughput and percentage of the RTX 4090's 165.2 TFLOP/s dense FP16 peak. Deep-fused includes its recomputation GEMM. TorchAudio computes the logit gradient in its forward pass, so its forward is slow and its backward consists of GEMMs alone.

| | Forward | | Backward | |
|---|---:|---:|---:|---:|
| Method | TFLOP/s | % peak | TFLOP/s | % peak |
| TorchAudio | 26.5 | 16.1 | 123.6 | 74.8 |
| Apex | 128.5 | 77.8 | 126.6 | 76.7 |
| Shallow-fused | **132.9** | **80.5** | **132.1** | **80.0** |
| Deep-fused | 126.3 | 76.4 | 79.1 | 47.9 |

Shallow-fused is thus a drop-in replacement for Apex that is faster above $10^8$ logits and adds no FLOPs, making it the variant we expect to use in production training; deep-fused suits memory-constrained settings such as long-form audio. The remaining experiments focus on shallow-fused.

### 4.4 Shallow-fused FlashTransducer across model sizes

In addition to the *medium* model, we evaluate a *small* model ($H = 512$, $V = 1024$), representative of monolingual RNN-T, and a *large* model ($H = 1024$, $V = 17408$), representative of the larger shared vocabularies of multilingual models.

**Runtime.** Once the lattice is large enough, shallow-fused is faster than Apex at all three sizes, by up to $1.18\times$, $1.11\times$ and $1.06\times$ for the small, medium and large models (Figure 6a). The speedup is largest for small $H$, where the GEMMs are cheapest and the fused passes are a larger share of the work. The break-even point shifts to more logits as $V$ grows, since a larger $V$ means fewer lattice cells, and hence fewer thread blocks, for the same number of logits.

**Memory.** Shallow-fused also uses up to 40% less peak memory than Apex on small lattices (Figure 6b), mainly from fusing the bias-gradient reduction. The saving falls to a few percent on large lattices, where $\mathbf{A}$ and $\mathbf{X}$ dominate.

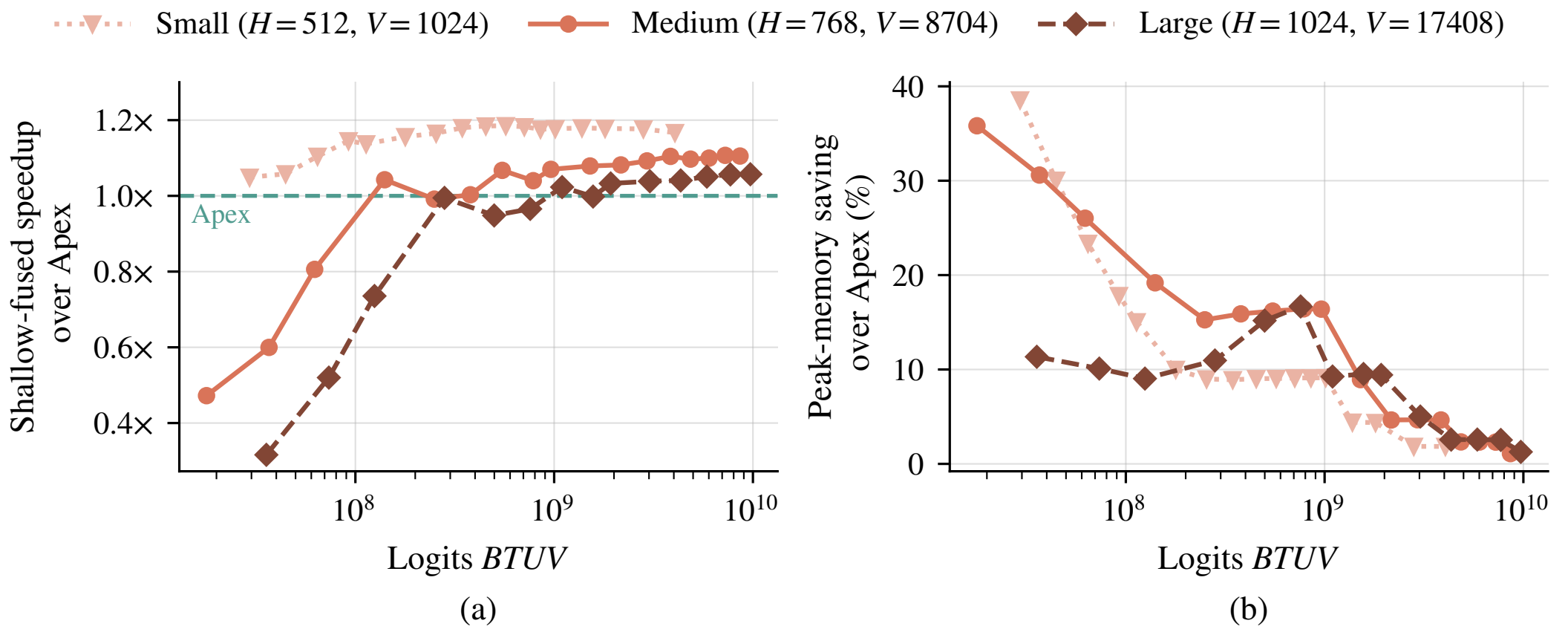

Figure 6: **Shallow-fused outperforms Apex at every model size once the lattice is large enough; the speedup is largest for the small model.** (a) Forward + backward speedup of shallow-fused over Apex and (b) its peak-memory saving, against the number of logits $BTUV$.

### 4.5 End-to-end training with memory-aware batch splitting

Finally, we apply memory-aware batch splitting to both Apex and shallow-fused in end-to-end training, looking for a threshold $\tau$ that gives both high throughput and a small memory footprint. Encoder and decoder configurations are given in Section A.3.

Figure 7 plots training throughput against peak memory as $\tau$ varies from per-sample (one utterance per group) to full-batch (a single group) training. For both methods, small groups under-utilise the GPU: per-sample training is over 20% slower than full-batch. Throughput saturates around $\tau = 2^{16}$–$2^{17}$ while peak memory keeps growing, so a moderate $\tau$ retains most of the throughput at a fraction of the memory. At $\tau = 2^{17}$, shallow-fused matches full-batch Apex throughput (within $-0.1$ to $+2.8\%$) at 52–67% of its peak memory. Shallow-fused is faster than Apex at every $\tau$ for the small model, and from $\tau = 2^{16}$ and $\tau = 2^{17}$ onwards for the medium and large models, respectively.

Because batch splitting bounds joint memory by $\tau$ regardless of batch size, the freed memory can also accommodate a larger encoder and decoder batch, which may further raise throughput.

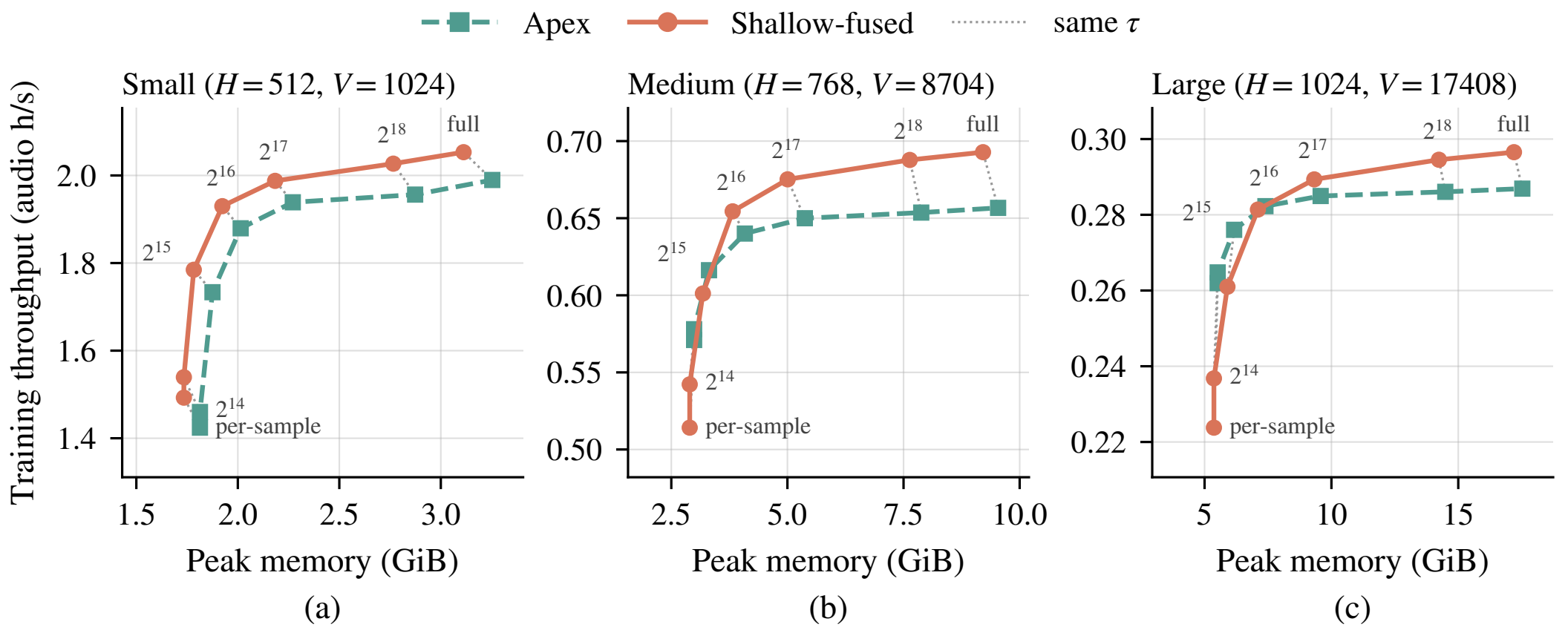

Figure 7: **With memory-aware batch splitting, shallow-fused matches full-batch Apex throughput at 52–67% of its peak memory.** End-to-end training throughput against peak memory as the split threshold $\tau$ (point labels) varies from per-sample to full-batch training, for the (a) small, (b) medium and (c) large models. Dotted lines join the two methods at the same $\tau$.

# 5 Conclusion

We introduced FlashTransducer, a family of exact, IO-aware fused kernels for the RNN-T joint network and loss. Deep-fused FlashTransducer reduces joint memory from $\mathcal{O}(BTU(V + H))$ to $\mathcal{O}(BTU)$. Shallow-fused FlashTransducer removes the memory-bound passes over the logits at no extra GEMM cost and, with memory-aware batch splitting, matches full-batch Apex throughput at 52–67% of its peak memory. Together, they free GPU memory for larger models, longer utterances and larger vocabularies.

# A Algorithm Details

## A.1 Deep-fused FlashTransducer: backward pass

Algorithm 4 takes the inputs $\mathbf{f}, \mathbf{g}, \mathbf{W}, \mathbf{b}$, the LogSumExp $\mathbf{D}$ saved by the forward pass, and the DP variables $\boldsymbol{\alpha}, \boldsymbol{\beta}$ and loss $\mathcal{L}_{\text{RNN-T}}$, and writes only the gradients $\mathbf{dW}, \mathbf{db}, \mathbf{df}, \mathbf{dg}$.

**Algorithm 4:** Deep-fused FlashTransducer Backward Pass

**Input** (DRAM): $\mathbf{f} \in \mathbb{R}^{B \times T \times H}$, $\mathbf{g} \in \mathbb{R}^{B \times U \times H}$, $\mathbf{W} \in \mathbb{R}^{H \times V}$, $\mathbf{b} \in \mathbb{R}^{V}$; $\mathbf{D}, \boldsymbol{\alpha}, \boldsymbol{\beta} \in \mathbb{R}^{B \times T \times U}$, $\mathcal{L}_{\text{RNN-T}} \in \mathbb{R}$.

**Output** (DRAM): $\mathbf{dW} \in \mathbb{R}^{H \times V}$, $\mathbf{db} \in \mathbb{R}^{V}$, $\mathbf{df} \in \mathbb{R}^{B \times T \times H}$, $\mathbf{dg} \in \mathbb{R}^{B \times U \times H}$.

**Tiles** (SRAM): $\mathbf{A}_{\text{tile}}, \mathbf{dA}_{\text{tile}} \in \mathbb{R}^{b_T \times b_U \times b_H}$, $\mathbf{X}_{\text{tile}}, \mathbf{dX}_{\text{tile}} \in \mathbb{R}^{b_T \times b_U \times b_V}$; $\mathbf{D}_{\text{tile}}, \boldsymbol{\alpha}_{\text{tile}}, \boldsymbol{\beta}_{\text{tile}} \in \mathbb{R}^{b_T \times b_U}$.

- **launch grid** $(b, i, j, v)$: $1 \leq b \leq B, 1 \leq i \leq \lceil T/b_T \rceil, 1 \leq j \leq \lceil U/b_U \rceil, 1 \leq v \leq \lceil V/b_V \rceil$
  - $\mathbf{X}_{\text{tile}} \leftarrow \text{broadcast}\big(\mathbf{b}_{[v]}\big)$
  - **for** $1 \leq h \leq \lceil H/b_H \rceil$ **do** ▷ pass 1: recompute $\mathrm{X}_{\text{tile}}$
    - load $\mathbf{f}_{[b,i,h]}, \mathbf{g}_{[b,j,h]}, \mathbf{W}_{[h,v]}$
    - $\mathbf{A}_{\text{tile}} \leftarrow \text{ReLU}\big(\mathbf{f}_{[b,i,h]} \oplus \mathbf{g}_{[b,j,h]}\big)$
    - $\mathbf{X}_{\text{tile}} \leftarrow \mathbf{X}_{\text{tile}} + \mathbf{A}_{\text{tile}} \mathbf{W}_{[h,v]}$
  - **end for**
  - load $\mathbf{D}_{[b,i,j]}, \boldsymbol{\alpha}_{[b,i,j]}, \boldsymbol{\beta}_{[b,i,j]}$
  - $\mathbf{dX}_{\text{tile}} \leftarrow \text{dLdX}(\mathbf{X}_{\text{tile}}, \mathbf{D}_{\text{tile}}, \boldsymbol{\alpha}_{\text{tile}}, \boldsymbol{\beta}_{\text{tile}}, \mathcal{L}_{\text{RNN-T}})$
  - **for** $1 \leq h \leq \lceil H/b_H \rceil$ **do** ▷ pass 2: $\mathrm{dW}$
    - load $\mathbf{f}_{[b,i,h]}, \mathbf{g}_{[b,j,h]}$
    - $\mathbf{A}_{\text{tile}} \leftarrow \text{ReLU}\big(\mathbf{f}_{[b,i,h]} \oplus \mathbf{g}_{[b,j,h]}\big)$
    - atomic add $\mathbf{dW}_{[h,v]} \leftarrow \mathbf{dW}_{[h,v]} + \mathbf{A}_{\text{tile}}^{\top} \mathbf{dX}_{\text{tile}}$
  - **end for**
  - atomic add $\mathbf{db}_{[v]} \leftarrow \mathbf{db}_{[v]} + \sum_{t,u} \mathbf{dX}_{\text{tile}}$
  - **for** $1 \leq h \leq \lceil H/b_H \rceil$ **do** ▷ pass 3: $\mathrm{df}, \mathrm{dg}$
    - load $\mathbf{f}_{[b,i,h]}, \mathbf{g}_{[b,j,h]}, \mathbf{W}_{[h,v]}$
    - $\mathbf{dA}_{\text{tile}} \leftarrow \big(\mathbf{dX}_{\text{tile}} \mathbf{W}_{[h,v]}^{\top}\big) \odot \mathbb{1}\big[\mathbf{f}_{[b,i,h]} \oplus \mathbf{g}_{[b,j,h]} > 0\big]$
    - atomic add $\mathbf{df}_{[b,i,h]} \leftarrow \mathbf{df}_{[b,i,h]} + \sum_{u} \mathbf{dA}_{\text{tile}}$
    - atomic add $\mathbf{dg}_{[b,j,h]} \leftarrow \mathbf{dg}_{[b,j,h]} + \sum_{t} \mathbf{dA}_{\text{tile}}$
  - **end for**
- **end**

**Parallelising over $V$.** In the forward pass, the LogSumExp over $V$ forces each thread block to loop over the whole vocabulary. In the backward pass $\mathbf{D}$ is known, so $\mathbf{dX}$ is elementwise over $V$ and each vocabulary tile can be processed independently. The grid therefore also spans $V$, launching $\lceil V/b_V \rceil$ times more thread blocks than the forward pass, enough to fill the GPU.

**Three passes over $H$.** Each thread block streams over $H$ three times:

1. It recomputes $\mathbf{X}_{\text{tile}}$ and forms $\mathbf{dX}_{\text{tile}}$ from $\mathbf{X}_{\text{tile}}, \mathbf{D}, \boldsymbol{\alpha}, \boldsymbol{\beta}$; $\mathbf{dX}_{\text{tile}}$ then stays in SRAM.
2. It recomputes $\mathbf{A}_{\text{tile}}$ and accumulates $\mathbf{dW} \mathrel{+}= \mathbf{A}_{\text{tile}}^{\top} \mathbf{dX}_{\text{tile}}$, then $\mathbf{db} \mathrel{+}= \sum_{t,u} \mathbf{dX}_{\text{tile}}$.

3. It computes $\mathbf{dA}_{\text{tile}}$, recomputing the ReLU mask from $\mathbf{f}, \mathbf{g}$ rather than storing it, and reduces it into $\mathbf{df}$ over $u$ and $\mathbf{dg}$ over $t$.

These passes perform three GEMMs: the recomputation of $\mathbf{X}$, plus the $\mathbf{dW}$ and $\mathbf{dA}$ GEMMs of the standard backward pass.

**Atomic accumulation.** Every output is shared across thread blocks, so all writes are atomic adds. Each $\mathbf{dW}_{[h,v]}$ and $\mathbf{db}_{[v]}$ tile receives contributions from all $B\lceil T/b_T \rceil \lceil U/b_U \rceil$ blocks with the same $v$; each $\mathbf{df}_{[b,i,h]}$ tile from all $j$ and $v$ tiles; and each $\mathbf{dg}_{[b,j,h]}$ tile from all $i$ and $v$ tiles. Conflicting atomics are serialised, so contention grows with the number of lattice tiles. Together with the repeated loads of $\mathbf{f}, \mathbf{g}, \mathbf{W}$ across the three passes, this keeps the backward kernel well below peak GEMM throughput (Section A.4).

## A.2 Shallow-fused FlashTransducer: backward pass

Algorithm 5 takes the materialised $\mathbf{A}$ and $\mathbf{X}$, the weights $\mathbf{W}$, the saved LogSumExp $\mathbf{D}$, and the DP variables $\boldsymbol{\alpha}, \boldsymbol{\beta}$ and loss $\mathcal{L}_{\text{RNN-T}}$. The fused kernel writes $\mathbf{dX}$, $\mathbf{dA}$ and $\mathbf{db}$; PyTorch then computes $\mathbf{dW}, \mathbf{df}, \mathbf{dg}$.

**Algorithm 5:** Shallow-fused FlashTransducer Backward Pass

**Input** (DRAM): $\mathbf{A} \in \mathbb{R}^{B \times T \times U \times H}$, $\mathbf{W} \in \mathbb{R}^{H \times V}$, $\mathbf{X} \in \mathbb{R}^{B \times T \times U \times V}$; $\mathbf{D}, \boldsymbol{\alpha}, \boldsymbol{\beta} \in \mathbb{R}^{B \times T \times U}$, $\mathcal{L}_{\text{RNN-T}} \in \mathbb{R}$.

**Output** (DRAM): $\mathbf{dX} \in \mathbb{R}^{B \times T \times U \times V}$, $\mathbf{dA} \in \mathbb{R}^{B \times T \times U \times H}$, $\mathbf{dW} \in \mathbb{R}^{H \times V}$, $\mathbf{db} \in \mathbb{R}^{V}$, $\mathbf{df} \in \mathbb{R}^{B \times T \times H}$, $\mathbf{dg} \in \mathbb{R}^{B \times U \times H}$.

**Tiles** (SRAM): $\mathbf{X}_{\text{tile}}, \mathbf{dX}_{\text{tile}} \in \mathbb{R}^{b_T \times b_U \times b_V}$, $\mathbf{W}_{\text{tile}} \in \mathbb{R}^{b_H \times b_V}$, $\mathbf{dA}_{\text{acc}} \in \mathbb{R}^{b_T \times b_U \times b_H}$; $\mathbf{D}_{\text{tile}}, \boldsymbol{\alpha}_{\text{tile}}, \boldsymbol{\beta}_{\text{tile}} \in \mathbb{R}^{b_T \times b_U}$.

- **launch grid** $(b, i, j)$: $1 \le b \le B, 1 \le i \le \lceil T/b_T \rceil, 1 \le j \le \lceil U/b_U \rceil$
  - load $\mathbf{D}_{[b,i,j]}, \boldsymbol{\alpha}_{[b,i,j]}, \boldsymbol{\beta}_{[b,i,j]}$
  - **for** $1 \le h \le \lceil H/b_H \rceil$ **do**
    - $\mathbf{dA}_{\text{acc}} \leftarrow 0$
    - **for** $1 \le v \le \lceil V/b_V \rceil$ **do**
      - load $\mathbf{X}_{\text{tile}} \leftarrow \mathbf{X}_{[b,i,j,v]}, \mathbf{W}_{\text{tile}} \leftarrow \mathbf{W}_{[h,v]}$
      - $\mathbf{dX}_{\text{tile}} \leftarrow \text{dLdX}(\mathbf{X}_{\text{tile}}, \mathbf{D}_{\text{tile}}, \boldsymbol{\alpha}_{\text{tile}}, \boldsymbol{\beta}_{\text{tile}}, \mathcal{L}_{\text{RNN-T}})$ ▷ recomputed per $H$ tile
      - **if** $h = \lceil H/b_H \rceil$ **then** ▷ last $H$ tile only
        - store $\mathbf{dX}_{\text{tile}} \rightarrow \mathbf{dX}_{[b,i,j,v]}$ ▷ overwrites X in place
        - atomic add $\mathbf{db}_{[v]} \leftarrow \mathbf{db}_{[v]} + \sum_{t,u} \mathbf{dX}_{\text{tile}}$
      - **end if**
      - $\mathbf{dA}_{\text{acc}} \leftarrow \mathbf{dA}_{\text{acc}} + \mathbf{dX}_{\text{tile}} \mathbf{W}_{\text{tile}}^{\top}$
    - **end for**
    - store $\mathbf{dA}_{\text{acc}} \rightarrow \mathbf{dA}_{[b,i,j,h]}$ ▷ single writer
  - **end for**
- **end**
- **post kernel** (PyTorch): $\mathbf{dW} \leftarrow \mathbf{A}^{\top} \mathbf{dX}$, $\mathbf{df} \leftarrow \sum_{u} \mathbf{dA}$, $\mathbf{dg} \leftarrow \sum_{t} \mathbf{dA}$

**Loop order.** As in the forward pass, each thread block owns one $b_T \times b_U$ tile of lattice cells. The outer loop runs over $H$ tiles and the inner loop over $V$ tiles, so each block accumulates a $\mathbf{dA}$ tile over the full vocabulary before writing it, and every $\mathbf{dA}$ tile has a single writer. The only atomics are for $\mathbf{db}$: on the last $H$ tile, each block adds the column sums of its $\mathbf{dX}$ tiles into the $V$-length $\mathbf{db}$, adding negligible traffic. This is the key difference from the deep-fused backward pass, which parallelises over $V$ and accumulates every gradient atomically.

**On-the-fly $\mathbf{dX}$.** $\mathbf{dX}$ is never read from DRAM. For each $V$ tile, it is computed from $\mathbf{X}_{\text{tile}}, \mathbf{D}, \boldsymbol{\alpha}, \boldsymbol{\beta}$ and consumed immediately by the $\mathbf{dA}$ GEMM. Hence $\mathbf{X}$ is read $\lceil H/b_H \rceil$ times and $\mathbf{dX}$ is written once, on the last $H$ tile. A larger $b_H$ reduces these re-reads, but is bounded by the register and shared-memory footprint of $\mathbf{dA}_{\text{acc}}$.

**In-place aliasing.** $\mathbf{dX}$ overwrites $\mathbf{X}$ in the same buffer. This is safe because each block touches only its own lattice cells, and on the last $H$ tile each $\mathbf{X}_{\text{tile}}$ is read before being overwritten.

**Post-kernel operations.** PyTorch computes $\mathbf{dW} = \mathbf{A}^\top \mathbf{dX}$ with a standard GEMM and $\mathbf{df}, \mathbf{dg}$ as reductions of $\mathbf{dA}$. The GEMM count therefore matches the standard backward pass: $\mathbf{dA}$ inside the fused kernel and $\mathbf{dW}$ in PyTorch.

## A.3 Model configurations

Table 2 lists the three RNN-T models, which use LSTM encoders and decoders. Input features are 80-dimensional log-mel filterbanks, stacked and subsampled by a factor of 3 into 240-dimensional features at a 30 ms frame rate. The encoder applies the pre-RNN LSTM layers, a time-stacking layer that concatenates adjacent frames (factor 2, 60 ms frame rate), and the post-RNN LSTM layers. The decoder embeds the previous label and applies a stack of LSTM layers. The joint network projects the encoder and decoder outputs to $H$, adds them, and applies a ReLU and a linear projection to the $V$ output tokens, including blank. Full configurations are available at https://github.com/MyrtleSoftware/caiman-asr.

Table 2: **Model configurations.** $V$ includes the blank token.

| | Small | Medium | Large |
|---|---:|---:|---:|
| Encoder layers (pre + post) | 2 + 3 | 2 + 6 | 2 + 6 |
| Encoder hidden size | 1024 | 1024 | 1536 |
| Decoder layers | 2 | 2 | 2 |
| Decoder hidden size | 512 | 512 | 768 |
| Joint hidden size $H$ | 512 | 768 | 1024 |
| Vocabulary size $V$ | 1024 | 8704 | 17408 |
| Parameters | 49M | 85M | 196M |

## A.4 Cost of atomic accumulation in the deep-fused backward pass

To isolate the cost of atomic accumulation, we replace the atomic adds of Algorithm 4 with plain stores and time the backward pass at the median shape (Table 3). The ablation produces incorrect gradients and is used for timing only; the GEMM work is identical across variants.

Atomics account for 7.3 ms, or 16% of the backward time. Most of this comes from $\mathbf{dW}$ (5.7 ms), since every lattice tile accumulates a full partial product into the same $\mathbf{dW}$ tiles; the $\mathbf{df}$ and $\mathbf{dg}$ atomics cost only 0.9 ms. Without atomics, the backward pass reaches 56.7% of peak, still well below shallow-fused's 80%. The remaining gap comes from the repeated loads of $\mathbf{f}, \mathbf{g}, \mathbf{W}$ across the three passes over $H$ (Section A.1).

Table 3: **Atomics cost 16% of the deep-fused backward pass, mostly from $\mathbf{dW}$.** Backward time and tensor-core utilisation at the median shape, with atomic adds selectively replaced by plain stores. All variants execute the same three GEMMs.

| Variant | Backward (ms) | % peak |
| --- | ---: | ---: |
| Atomic adds (default) | 45.96 | 47.9 |
| $\mathbf{df}, \mathbf{dg} \rightarrow$ plain stores | 45.04 | 48.6 |
| $\mathbf{dW} \rightarrow$ plain stores | 40.27 | 54.4 |
| All $\rightarrow$ plain stores | 38.62 | 56.7 |